\documentclass[11pt,a4paper]{article}
\usepackage[T1]{fontenc}
\IfFileExists{lmodern.sty}{\usepackage{lmodern}}{}
\usepackage[left=27mm,right=27mm,top=26mm,bottom=26mm,headheight=15pt,footskip=12mm]{geometry}
\usepackage{amsmath,amssymb,amsthm,booktabs,xcolor,tikz,fancyhdr}
\usepackage[unicode,bookmarksnumbered]{hyperref}
\definecolor{ink}{HTML}{173754}
\definecolor{sea}{HTML}{006B68}
\definecolor{rust}{HTML}{B74B29}
\hypersetup{colorlinks=true,linkcolor=sea,citecolor=sea,urlcolor=sea}
\newcommand{\e}{\mathrm e}
\newcommand{\dd}{\mathrm d}
\newcommand{\eps}{\varepsilon}
\newcommand{\unif}{\mathbf u}
\newcommand{\doi}[1]{\href{https://doi.org/#1}{\texttt{#1}}}
\theoremstyle{definition}
\newtheorem{theorem}{Theorem}[section]
\newtheorem{proposition}[theorem]{Proposition}
\newtheorem{lemma}[theorem]{Lemma}
\newtheorem{corollary}[theorem]{Corollary}
\usepackage{titlesec}
\titleformat{\section}{\large\bfseries\color{ink}}{\thesection}{.7em}{}
\titleformat{\subsection}{\normalsize\bfseries\color{sea}}{\thesubsection}{.65em}{}
\numberwithin{equation}{section}
\allowdisplaybreaks[1]
\title{Feedback in International AI Research: Aggregate and National Models}
\author{Xing Liang}
\hypersetup{pdfauthor={Xing Liang},pdftitle={Feedback in International AI Research: Aggregate and National Models}}
\date{}
\begin{document}
\thispagestyle{plain}
\begin{center}
{\color{sea}\small\sffamily RESEARCH ARTICLE \enspace / \enspace WORKING PAPER}\par\medskip
{\LARGE\bfseries\color{ink} Feedback in International AI Research\par}
{\large\bfseries\color{ink} Blow-up, Coexistence and Exclusion in Two Models of AI Capacity\par}\medskip
{\large\bfseries Xing Liang\par}\smallskip
{\small School of Mathematical Sciences and Institute of Geometry and Physics,\\
University of Science and Technology of China, Hefei, Anhui 230026, China\par
Hefei National Laboratory, Hefei 230088, China\par
\href{mailto:xliang@ustc.edu.cn}{\texttt{xliang@ustc.edu.cn}}\par}
\end{center}
\begin{quote}\small
\textbf{Abstract.}\quad Validated output expands AI research capacity, which in turn raises output. When computing resources are reallocated across countries, does existing AI capacity move with them? We compare two models with the same aggregate accumulation law. One assigns unshared capacity in proportion to current compute. In the other, each country accumulates capacity from its own output. With matched initial conditions and parameters, the first model can approach equality and have infinite calendar lifetime while the second preserves all compute shares, excludes followers from the limiting output distribution and blows up in finite calendar time. Both are global in research rounds. For national accumulation we construct a weighted energy proving convergence under finite cumulative diffusion, derive tests for equality and exclusion on the uniform network, and characterize absolute loss of computing capacity through the distribution of absorption times.
\end{quote}

\section{Three outcomes of competition}
How much computing capacity can a country use? How much AI research capacity does it control? What fraction of validated results does it produce? If the three shares coincide at all times, preserving a country's compute share also preserves its role in research. We allow them to adjust at different speeds. A follower can then accumulate unbounded amounts of both computing and AI research capacity while its share of output vanishes.

The relevant distinction is which research inputs can be replicated. Computer-aided chip design predates modern AI \cite{CAD}. Algorithm search gives an example of another potentially replicable input, the capacity to propose, test and revise designs \cite{AE}. A validated improvement deployed as a research tool can expand the supply of research labor in the next round. The same mechanism may apply to earlier technologies. Tasks tied to a fixed experimental cycle require a separate waiting time.

Work on research spillovers and absorptive capacity \cite{CH,BS} motivates distinguishing access, replication and independent improvement. Models of AI races and feedback in innovation \cite{ABS,DHHK} raise questions about incentives and growth. We connect these issues by analyzing selection in research rounds and deriving calendar lifetime from the durations of two tasks. The thresholds are conditional on the model and give neither country rankings nor forecast dates.

The main comparison is Theorem~\ref{th:contrast} and Table~\ref{tab:diff}. Sections~\ref{sec:agg} and \ref{sec:model} formulate aggregate and national accumulation. Section~\ref{sec:time} gives the common lifetime test. We then study national shares and compare the models with identical parameters. The last applications concern absorption delays and strategic effort.

\clearpage
\section{Model I. A global AI stock}\label{sec:agg}
Let $s$ count research rounds continuously, with primes denoting differentiation in $s$. A single stock $A$ measures AI research capacity in units of effective labor across $n\ge2$ countries. Country $i$ holds a share $p_i$ of effective compute and produces validated results at rate $F_i$. Write $F=\sum_i F_i$ and $q_i=F_i/F$. Human research labor $H>0$ is shared equally. A fraction $d\in[0,1]$ of AI labor is also shared equally, with the remainder allocated by current compute shares. This gives
\begin{equation}\label{eq:agg}
\boxed{\begin{aligned}
 p_i'&=q_i-p_i-D(\mathcal Lp)_i,\\
 \tau F_i'&=\sqrt{p_i}\big[(H+dA)/n+(1-d)Ap_i\big]-F_i,\\
 A'&=kF,\qquad k=\eta Q .
\end{aligned}}
\end{equation}
Here $Q,\eta,\tau>0$ denote investment intensity, conversion efficiency and adjustment time for validation. Compute moves toward output shares and diffuses on an undirected network, with $(\mathcal Lp)_i=\sum_j a_{ij}(p_i-p_j)$ and $a_{ij}=a_{ji}\ge0$. Take $D\ge0$ constant in this section and $p_i(0),F_i(0)>0$, $\sum_i p_i(0)=1$, $A(0)\ge0$. For fixed $p$, more $A$ raises target output, while $F$ builds up $A$. Set $\unif=(1/n,\ldots,1/n)$ and write
\[
\begin{aligned}
 &M=H+A,\quad z=F/M,\quad r=d+(1-d)H/M,\\
 &g(x,r)=\sqrt x\,[r/n+(1-r)x],\quad g_i=g(p_i,r),\quad
 B=\sum_i g_i,\quad f_i=g_i/B,\quad c=B/(\tau z).
\end{aligned}
\]
Differentiating gives
\begin{equation}\label{eq:aggnorm}
 q'=c(f-q),\quad M'/M=kz,\quad r'=-kz(r-d),\quad
 \tau z'=B-z-\tau kz^2 .
\end{equation}

\begin{theorem}\label{th:agg}
Model \eqref{eq:agg} has a unique solution for all finite rounds, with $p,q$ positive probability vectors. If $d>0$, or if $D>0$ and the graph is connected, all $p_i,q_i$ stay bounded away from zero.

For $D=0$, $p,q$ always converge to the same vector. At $d=0$ it is uniform on a nonempty subset. If $0\le d<1/2$ and initially $p_1\ge p_j$, $q_1\ge q_j$ with at least one strict inequality for each $j>1$, then
\begin{equation}\label{eq:aggshare}
 \lambda=\frac{d}{n(1-d)},\quad
 p_1\to P=\frac{1+\sqrt{1-4(n-1)\lambda^2}}{2},\qquad
 p_j\to\frac{1-P}{n-1}\quad(j>1).
\end{equation}
In particular, only country 1 retains a positive limiting share when $d=0$.
\end{theorem}
\begin{proof}
Local uniqueness holds in the positive region. Summation and variation of constants preserve normalization and positivity, with $p_i'\ge-(1+D\mathcal L_{ii})p_i$. Since $\sum\sqrt{p_i}\ge1$ and $\sum p_i^{3/2}\ge1/\sqrt n$, we have $1/n\le B\le1$. Thus $z,c$ have positive upper and lower bounds, $M$ grows at most exponentially, solutions continue, and $r\to d$ exponentially. If $d>0$, take $0<\eps\le(d/n)^2$ sufficiently small. The region $p_i,q_i\ge\eps$ is invariant since $f_i\ge d\sqrt\eps/n\ge\eps$ there and diffusion acts nonnegatively at minima. For $D>0$ on a connected graph,
\[
 p(s+1)\ge\e^{-1}\exp(-D\mathcal L)p(s).
\]
Shifting $-D\mathcal L$ by a sufficiently large scalar matrix and expanding the exponential shows strict positivity of every entry by connectivity. This bounds $p_i$ below, and $g_i\ge\sqrt{p_i}\min\{1/n,p_i\}$ gives the same for $q_i$.

Now set $D=0$, $v=p'=q-p$, $I=\sum_i v_i^2/p_i$ and define
\[
 U=\sum_i\left(\frac{2r}{n}\sqrt{p_i}+\frac{2(1-r)}3 p_i^{3/2}\right),
 \qquad \mathcal E=\frac{\tau z}2 I-U .
\]
Using $\tau z v_i'=g_i-Bp_i-(B+\tau z)v_i$, $U_{p_i}=g_i/p_i$ and $\sum_i v_i=0$ gives
\[
\begin{aligned}
 \mathcal E'&=-\left(B+\tau z-\frac{\tau z'}2\right)I
 -\frac{\tau z}2\sum_i\frac{v_i^3}{p_i^2}-U_r r'\\
 &\le-\tfrac12(B+\tau z+z+\tau kz^2)I+C|r'| ,
\end{aligned}
\]
where $v_i\ge-p_i$ was used. Since $\mathcal E$ is bounded below and $r'$ is integrable, $\int_0^\infty |v|^2\,\dd s<\infty$. Moreover $v'$ is bounded and uniformly continuous because the normalized variables are Lipschitz, $g$ is continuous up to the boundary and $z$ stays positive uniformly. Thus $v\to0$, and uniform continuity of $v'$ then yields $v'\to0$.

Every cluster point $x$ satisfies $g(x_i,d)=B_*x_i$, where $B_*=\sum_i g(x_i,d)$. The positive entries coincide for $d=0$, and $d=1$ gives full equality. Otherwise every entry is positive and $\sqrt{x_i}$ solves
\[
 (1-d)y^2-B_*y+d/n=0.
\]
Two distinct shares $X>Y$ satisfy $XY=\lambda^2$ and $jX+(n-j)Y=1$ for some integer $j$. There are only finitely many candidates, so connectedness of the cluster set gives convergence.

Finally put $x=p_1-p_j$, $y=q_1-q_j$. Then $x'=y-x$ and $y'=c(C_jx-y)$, where $C_j$ is the divided difference of $g(\cdot,r)$ between the two shares, divided by $B$, using the derivative at equality. Since $C_j>0$, the stated ordering makes both gaps strictly positive for $s>0$. If the two limits shared the maximum $X$, then
\[
 C_j\longrightarrow\frac{g_x(X,d)}{B_*}
 =\frac12+\frac{(1-d)X}{d/n+(1-d)X}>1 ,
\]
since $X\ge1/n$ and $d<1/2$. Thus $\min(x,y)$ is eventually nondecreasing, contradicting convergence to zero. The maximum is unique. For $d>0$, $X(1-X)=(n-1)\lambda^2$ and $X>1/n$ select the larger root in \eqref{eq:aggshare}.
\end{proof}

\paragraph{Local stability of equality.} Let $\lambda_2$ be the second smallest eigenvalue of $\mathcal L$. At the normalized equilibrium $p=q=\unif$, $r=d$, $z=z_*$, the positive root $z_*$ solves $z+\tau kz^2=1/\sqrt n$. On the tangent space $f_p=(3/2-d)I_n$ and $f_r=0$. Thus each nonconstant mode $\lambda_j$ has characteristic polynomial
\[
 (\mu+1+D\lambda_j)(\mu+c_*)-c_*(3/2-d),\qquad c_*=1/(\sqrt n\,\tau z_*).
\]
The other eigenvalues are $-kz_*$ and $-1/\tau-2kz_*$. Hence equality is locally exponentially stable for $d+D\lambda_2>1/2$, unstable below this threshold and nonhyperbolic at equality.

For $D=0$ two distinct positive limiting shares would require $0<d<1$ and, with $\lambda=d/[n(1-d)]$, $1=jX+(n-j)Y\ge 2\sqrt{j(n-j)}\lambda\ge 2\sqrt{n-1}\lambda$. Thus $d>n/(n+2\sqrt{n-1})$ forces all positive initial states to converge to equality, exponentially by the local stability test above.

\paragraph{Exclusion rates and blow-up.} Let $D=d=0$ with country 1 leading as in the theorem. Then $B\to1$, and scalar comparison in \eqref{eq:aggnorm} gives $kz\to\rho=\rho(1)$ with $\tau\rho^2+\rho=k$. Hence $c\to\gamma=1/\tau+\rho$. Set $b=\min\{1,\gamma,2\rho\}$. For every $i>1$,
\[
 \lim_{s\to\infty}\frac{-\log p_i}{s}=b,\qquad
 \lim_{s\to\infty}\frac{-\log q_i}{s}=\min\{\gamma,\rho+b/2,3b/2\}.
\]
Indeed $r=\e^{-\rho s+o(s)}$. For small $a_0\le n^{-2}$ the bounds $p_i,q_i\ge a_0r^2$ persist since $f_i\ge\sqrt{a_0}r^2/n$ at the boundary. Using also $p_i'\ge-p_i$, $q_i'\ge-cq_i$ and $p_i'+p_i=q_i$ bounds the first limsup by $b$. Conversely, fix $0<\xi<b$. Since $p_i\to0$, eventually $g_i/(\tau z)\le\eps p_i+C_\eps r^2$ for arbitrarily small $\eps>0$. Choose $N>1/(\gamma-\xi)$ and then $N\eps<1-\xi$. This gives
\[
 (p_i+Nq_i)'+\xi(p_i+Nq_i)\le NC_\eps r^2 .
\]
Integration gives $p_i=O(\e^{-\xi s})$, proving the first limit. In $q_i'+cq_i=g_i/(\tau z)$ the forcing has decay exponent $\min\{\rho+b/2,3b/2\}$. Bounding the forcing and the integrating factor between exponentials with arbitrarily close rates yields the second limit.

Thus $B-1$ decays exponentially. Along the symmetric trajectory $p=q=\unif$, $B=1/\sqrt n$ identically. The aggregate equations in \eqref{eq:aggnorm} allow the clock criterion of Theorem~\ref{th:time} below to apply in both cases. In the notation of Section~\ref{sec:time}, $\ell$ is a fixed wait per round, $\delta$ the workload growth rate and $K=\kappa Q$ the per-round growth rate of compute efficiency. Thus
\[
 T<\infty\quad\Longleftrightarrow\quad
 \ell=0,\qquad Q>\max\left\{\frac\delta\kappa,
 \frac{\delta(1+\tau\delta)}{\eta B_*}\right\}.
\]
Use $B_*=1$ for the exclusion case and $B_*=1/\sqrt n$ for symmetry or exponential convergence to it.

\section{Model II. National accumulation of AI research capacity}\label{sec:model}
Retain the rounds, compute shares and validated output of the preceding section. Give each country a separate state variable $A_i$ for AI research capacity under its own control. Human labor is still evenly distributed. Write
\begin{equation}\label{eq:access}
 X_i=H/n+A_i,\quad M=\sum_i X_i,\quad F=\sum_i F_i,\quad
 L_i=(1-d)X_i+dM/n .
\end{equation}
A fraction $d\in[0,1]$ of AI labor is made equally accessible. Thus $L_i=H/n+(1-d)A_i+(d/n)\sum_j A_j$ measures labor available to country $i$. This allocation conserves a finite supply of service, $\sum L_i=M$. A tool that can be replicated without cost or limit would call for a different constraint.

Keep the same graph Laplacian $\mathcal L$ and conversion coefficient $k=\eta Q$, now allowing any locally integrable diffusion intensity $D(s)\ge0$. The national equations are
\begin{equation}\label{eq:main}
\boxed{\begin{aligned}
 p_i'&=F_i/F-p_i-D(\mathcal Lp)_i,\\
 \tau F_i'&=\sqrt{p_i}\left[\frac Hn+(1-d)A_i+\frac d n\sum_j A_j\right]-F_i,\\
 A_i'&=k F_i,\qquad i=1,\ldots,n .
\end{aligned}}
\end{equation}
Take $\tau>0$, $p_i(0),F_i(0)>0$, $\sum p_i(0)=1$ and $A_i(0)\ge0$. The first equation reallocates compute by output share. Graph diffusion models convergence in the conditions of use between neighbors \cite{MPL}. The second assumes that candidate supply scales with $L_i$ and that the elasticity of validation with respect to compute share is $1/2$, a stylized diminishing return to repeated tests. Actual output adjusts to its target over $\tau$ rounds. The third equation converts domestic results into capacity for further research. Holding other states fixed, the two cross derivatives are $\sqrt{p_i}(1-d+d/n)/\tau$ and $k$, both strictly positive.

Even knowing $\sum A_i$ and all $p_i$ does not determine the individual $A_i$. For instance, equal initial compute and output shares but unequal $A_i$ give different $F_i'$ immediately when $d<1$. Imposing $A_i=p_i\sum_j A_j$ would suppress this effect.

\subsection{Three share vectors and global existence}
Write $\unif=(1/n,\ldots,1/n)$ and set
\begin{equation}\label{eq:norm}
\begin{gathered}
 q_i=F_i/F,\quad w_i=X_i/M,\quad z=F/M,\quad h_i=d/n+(1-d)w_i,\\
 g_i=\sqrt{p_i}h_i,\quad B=\sum_i g_i,\quad f_i=g_i/B,\quad
 c=B/(\tau z),\quad \alpha=kz .
\end{gathered}
\end{equation}
Here $w_i$ measures control of total research labor and $h_i$ measures access. Equation \eqref{eq:main} becomes
\begin{equation}\label{eq:red}
\begin{aligned}
 p'&=q-p-D\mathcal Lp,& q'&=c(f-q),& w'&=\alpha(q-w),\\
 \tau z'&=B-z-\tau k z^2,& M'&=\alpha M .
\end{aligned}
\end{equation}

\begin{lemma}\label{lem:bound}
The solution exists uniquely with positive shares for all rounds. Each of $B,z,c,\alpha$ is bounded above and bounded away from zero, with $B\le1$. The stock $M$ grows between two positive exponentials, so $w_i-A_i/\sum_j A_j\to0$. For $d>0$ all coordinates of $p,q,w$ are bounded away from zero.
\end{lemma}
\begin{proof}
Local uniqueness holds in the positive region. Each share vector sums to one and variation of constants preserves positivity. Since $B\le\sum h_i=1$, we have $z\le Z=\max\{z(0),1\}$. On any bounded interval $z'\ge-(1/\tau+kZ)z$ and $p_i'\ge-(1+D\mathcal L_{ii})p_i$, giving positive lower bounds there, and likewise for $q_i,w_i$. Continuation follows.

To prevent the supports of $p$ and $w$ from separating, solve $x'=q-x$, $x(0)=p(0)$. For $v\ge0$, $\exp(-v\mathcal L)$ is nonnegative and has diagonal entries at least $1/n$. The first fact follows by shifting $-\mathcal L$ by a scalar matrix before expanding the exponential. The second follows from the constant eigenvector in the orthogonal spectral decomposition. Thus $p_i\ge x_i/n$. Choose $\sigma>0$ small enough that $x_i,q_i\ge\sigma w_i^2$ initially, $2\sigma kZ\le1$ and $\sigma\le n^{-3}$. These inequalities persist. At $x_i=\sigma w_i^2$,
\[
 (x_i-\sigma w_i^2)'=(1-2\sigma\alpha w_i)q_i+\sigma w_i^2(2\alpha-1)
 \ge2\sigma\alpha w_i^2(1-\sigma w_i)\ge0 .
\]
At $q_i=\sigma w_i^2$ we have $w_i'\le0$ and $f_i\ge\sqrt{p_i}w_i/n\ge\sigma w_i^2$. Hence $B\ge\sqrt{\sigma/n}\sum_i w_i^2/n\ge\sqrt{\sigma/n}/n^2$. Scalar comparison bounds $z$ away from zero and gives the other estimates.

For $d>0$ take $\eps$ to be the minimum of the initial shares and $(d/n)^2$. The region $p_i,q_i,w_i\ge\eps$ is invariant since $f_i\ge d\sqrt{p_i}/n\ge\eps$ and diffusion is nonnegative at a minimum.
\end{proof}

A country persists in a given variable if its share has positive lower limit. Relative exclusion means that its share tends to zero. Coexistence in that variable means persistence of every country. Absolute loss of compute also depends on the global scale.

\section{Research rounds and finite calendar lifetime}\label{sec:time}
Both models are global in research rounds. The results below apply to each model with its own $M,B,F$. Whether infinitely many rounds fit into finite calendar time requires an additional assumption about duration. Let $K=\kappa Q$, $S_0,a,\kappa,c_1,c_2>0$ and $\ell,\delta\ge0$. Define global effective compute $S$, national holdings $u_i$ and calendar time $t$ by
\begin{equation}\label{eq:clock}
\begin{aligned}
 S(s)&=S_0\e^{at(s)+Ks},\qquad u_i(t(s))=S(s)p_i(s),\\
 t'&=\ell+\e^{-at+\delta s}\big(c_1\e^{-Ks}+c_2/F\big),\qquad t(0)=0 .
\end{aligned}
\end{equation}
Work per round grows as $\e^{\delta s}$. Compute and validation are sequential tasks, constrained by computing capacity and by validated output, respectively. The common exogenous trend $\e^{at}$ has been removed from $F$. The irreducible calendar wait $\ell$ is distinct from $\tau$, measured in rounds. Put $T=\lim_{s\to\infty}t(s)$. If $T<\infty$, then $S,F,M$ all diverge as $t\uparrow T$.

\begin{theorem}\label{th:time}
For $b_0>0$ set $\rho(b_0)=(\sqrt{1+4\tau k b_0}-1)/(2\tau)$. The exact test for blow-up is
\begin{equation}\label{eq:test}
 T<\infty\quad\Longleftrightarrow\quad
 \ell=0,\quad \delta<K,\quad\int_0^\infty \frac{\e^{\delta s}}{F(s)}\,\dd s<\infty .
\end{equation}
If eventually $B\ge b_0>0$, then $\ell=0$ and $\delta<\min\{K,\rho(b_0)\}$ suffice. Blow-up always requires $\delta<\min\{K,\rho(1)\}$. If $B\to B_*>0$, then $\log F(s)/s\to\rho(B_*)$. If in addition $B-B_*\in L^1(0,\infty)$, then
\begin{equation}\label{eq:strict}
 \boxed{\quad T<\infty\quad\Longleftrightarrow\quad
 \ell=0,\qquad \delta<\min\{K,\rho(B_*)\} .\quad}
\end{equation}
In this last case, if blow-up occurs, set $\nu=\min\{K,\rho(B_*)\}-\delta$. Then $t'\sim C_t\e^{-\nu s}$ and $T-t\sim C_t\e^{-\nu s}/\nu$ for some $C_t>0$.
\end{theorem}
\begin{proof}
Direct integration gives
\[
 t(s)=\ell s+\frac1a\log\!\left(1+a\int_0^s
 \e^{(\delta-a\ell)v}\big(c_1\e^{-Kv}+c_2/F(v)\big)\,\dd v\right),
\]
which proves \eqref{eq:test}. Write $z_*=\rho(B_*)/k$. The identity
\[
 \tau(z-z_*)'=B-B_*-\big[1+\tau k(z+z_*)\big](z-z_*)
\]
gives $z\to z_*$ for $B\to B_*$ and an integrable error for integrable forcing. Now $M'/M=kz$ gives the logarithmic rate. For integrable error, $M\sim M_*\e^{\rho(B_*)s}$ and $F\sim z_*M_*\e^{\rho(B_*)s}$ with $M_*>0$. Substitution in the two durations gives the strict test and tail equivalents. Comparing $z$ with the scalar solutions for constant lower and upper bounds on $B$ yields exponential lower and upper bounds on $F$. This excludes blow-up even at equality in the necessary bound.
\end{proof}

When only convergence of $B$ is known, exponential rates alone do not decide $\delta=\rho(B_*)<K$. Put $\rho=\rho(B_*)$ and integrate $\tau\alpha'=kB-\alpha-\tau\alpha^2$ to obtain
\begin{equation}\label{eq:edge}
 (1+2\tau\rho)\log\frac{M(s)}{M(0)\e^{\rho s}}
 = k\int_0^s(B-B_*)\,\dd v-\tau(\alpha(s)-\alpha(0))
 -\tau\int_0^s(\alpha-\rho)^2\,\dd v .
\end{equation}
Since $z$ is bounded above and away from zero, \eqref{eq:edge} can be used directly in \eqref{eq:test}. In particular, integrability of $(B-B_*)_+$ precludes blow-up at the critical rate.

\section{Convergence and selection under finite cumulative diffusion}
Here and through Section~\ref{sec:const} we study the national model. Country $1$ is an initial common leader if $p_1\ge p_j,\ q_1\ge q_j,\ w_1\ge w_j$ for every $j>1$, with at least one strict inequality for each $j$. The uniform network has $\mathcal L=I-\mathbf 1\mathbf 1^T/n$, so $-\mathcal Lp=\unif-p$.

\begin{theorem}\label{th:van}
If $\int_0^\infty D(s)\,\dd s<\infty$, then $(p,q,w)\to(\pi,\pi,\pi)$ for a probability vector $\pi$.
\begin{itemize}
\item For $d=0$, $\pi$ is uniform on a nonempty subset and zero elsewhere. With no diffusion or on the uniform network, an initial common leader takes every limiting share.
\item For $d>0$ all countries coexist. A nonuniform $\pi$ requires $d<1$ and has exactly two levels $x>y>0$. If $j$ entries are large, then
\begin{equation}\label{eq:two}
 jx+(n-j)y=1,\qquad \sqrt{xy}=\lambda_d:=\frac{d}{n(1-d)} .
\end{equation}
\end{itemize}
\end{theorem}

\subsection{A weighted energy}
\begin{proof}
First suppose $d<1$. Put $r=1-d$, $v=q-p$ and $u=q-w$ (here $u$ denotes a share difference). Define
\begin{equation}\label{eq:energy}
\begin{gathered}
 I_p=\sum_i\frac{v_i^2}{p_i},\qquad I_h=\sum_i\frac{u_i^2}{h_i},\qquad
 \mathcal K=\frac{\tau z}{4}I_p+\frac{\tau z\alpha r}{2} I_h,\\
 \mathcal P=\prod_i h_i^{d/(nr)},\qquad \mathcal E=\mathcal P(\mathcal K-B).
\end{gathered}
\end{equation}
Take $\mathcal P=1$ for $d=0$. This factor corrects for the difference between available labor $h_i$ and controlled labor $w_i$. It is bounded above and away from zero, and
\[
 \frac{\mathcal P'}{\mathcal P}=\frac{d\alpha}{n}\sum_i\frac{u_i}{h_i}\le\alpha .
\]
Consider first the terms without diffusion. Equation \eqref{eq:red} gives
\[
 \tau z v_i'=g_i-Bp_i-(B+\tau z)v_i,\qquad
 \tau z u_i'=g_i-Bw_i-(B+\tau z\alpha)u_i .
\]
Differentiate and use $v_i\ge-p_i$, $ru_i\ge-h_i$ and $(z\alpha)'=2\alpha z'$ to obtain
\begin{align*}
 \left(\frac{\tau z}4 I_p\right)'&\le
 \sum_i\frac{g_i v_i}{2p_i}
 -\frac{B+\tau z+z+\tau z\alpha}{4}I_p,\\
 \left(\frac{\tau z\alpha r}2 I_h\right)'&\le
 r\alpha\sum_i\sqrt{p_i}u_i+B\frac{\mathcal P'}{\mathcal P}
 -r\alpha\left(z+\tfrac32\tau z\alpha\right) I_h .
\end{align*}
In the second line $-r\alpha B\sum_i w_i u_i/h_i=B\mathcal P'/\mathcal P$. The first terms on the two right sides sum to $B'$. The dissipation absorbs $\mathcal P'\mathcal K$ in the product rule, yielding
\begin{equation}\label{eq:dis}
 \mathcal E'\le-\mathcal P\left[\frac{B+\tau z+z}{4}I_p+
 r\alpha(z+\tau z\alpha)I_h\right]\qquad(D=0).
\end{equation}

Restore diffusion and set $\xi=-\mathcal Lp$. Then $|\xi_i|\le C$, $\xi_i\ge-Cp_i$. The additional term is exactly
\[
 D\mathcal P\left[-\frac{\tau z}4
 \sum_i\left(\frac{2v_i}{p_i}+\frac{v_i^2}{p_i^2}\right)\xi_i
 -\sum_i\frac{g_i}{2p_i}\xi_i\right]\le CD(1+I_p).
\]
For $\xi_i\ge0$ use $v_i/p_i\ge-1$ and for $\xi_i<0$ use $|\xi_i|\le Cp_i$. By Lemma~\ref{lem:bound}, $\mathcal E+C_0$ is comparable to $1+I_p+I_h$ for sufficiently large $C_0$. Gronwall's inequality first yields boundedness. Integration then gives $\int_0^\infty(I_p+I_h)\,\dd s<\infty$.

All shares are uniformly continuous because their derivatives are sums of bounded and integrable functions. Hence $v,u\to0$. Also $q'$ is uniformly continuous. For every fixed $l>0$, $p(s+l)-p(s)\to0$, so $q(s+l)-q(s)\to0$. Averaging $q'$ over a sufficiently short fixed interval therefore gives $q'\to0$. If $d=1$, take $\mathcal E=\tau z I_p/4-B$. The first dissipation estimate still applies, so $q-p\to0$ and $q'\to0$. The equation $(w-q)'=-\alpha(w-q)-q'$ gives $w-q\to0$.

At any accumulation point, $p=q=w=\pi$ and $g_i=B\pi_i$. Each positive coordinate satisfies
\begin{equation}\label{eq:root}
 (1-d)\pi_i-B\sqrt{\pi_i}+d/n=0 .
\end{equation}
For $d=0$ all positive entries coincide. For $d>0$ Lemma~\ref{lem:bound} excludes zeros. The quadratic in $\sqrt{\pi_i}$ gives \eqref{eq:two}, with only uniformity for $d=1$. The candidate vectors form a finite set. The limit set is connected as the nested intersection of closures of continuous trajectory tails. This proves convergence.

Finally, on the uniform network or with $D=0$, put $P=p_1-p_j$, $Y=q_1-q_j$ and $W=w_1-w_j$. For $d<1$,
\begin{equation}\label{eq:gaps}
\begin{gathered}
 P'=Y-(1+D)P,\qquad Y'=c(a_1P+a_2W-Y),\qquad W'=\alpha(Y-W),\\
 a_1=\frac{h_1+h_j}{2B(\sqrt{p_1}+\sqrt{p_j})},\qquad
 a_2=\frac{(1-d)(\sqrt{p_1}+\sqrt{p_j})}{2B}.
\end{gathered}
\end{equation}
Nonnegative, nonzero initial gaps become strictly positive at every positive time. If $d=0$ and both countries survive, then $a_1+a_2\to3/2$. Thus $m=\min(P,Y,W)$ eventually satisfies $m'\ge-Dm$ almost everywhere, keeping it bounded away from zero, a contradiction.
\end{proof}

\begin{corollary}\label{th:sel}
Under Theorem~\ref{th:van} with uniform or zero diffusion, assume an initial common leader and $0<d<1/2$. Its limiting share and each follower's limiting share are respectively
\[
 P_+=\frac{1+\sqrt{1-4(n-1)\lambda_d^2}}2,\qquad
 \frac{1-P_+}{n-1}.
\]
For $d=0$, if $j$ countries tie in all three initial shares and each is a common leader relative to every outsider, these $j$ countries take $1/j$ each and all outsiders are excluded.
\end{corollary}
\begin{proof}
At uniformity $a_1+a_2\to3/2-d>1$. At a tie of two high coordinates the limit is $1/2+\sqrt{x}/(\sqrt{x}+\sqrt y)>1$. The minimum-gap estimate excludes both ties. Only the larger root of \eqref{eq:two} is admissible since $\lambda_d<1/n$. For $d=0$ symmetry preserves the tie and the same estimate applies to each outsider.
\end{proof}

\subsection{How selection changes the blow-up threshold}
\begin{proposition}\label{pr:subset}
If $d=0$ and $D\in L^1(0,\infty)$, let $j$ be the number of survivors. Then $B-1/\sqrt j$ is integrable, so $B_*=1/\sqrt j$ in \eqref{eq:strict}. Equivalently, blow-up occurs precisely when
\[
 \ell=0,\qquad Q>\max\left\{\frac{\delta}{\kappa},
 \frac{\sqrt j\,\delta(1+\tau\delta)}{\eta}\right\}.
\]
\end{proposition}
\begin{proof}
For each excluded country the equations for $(q_i,p_i,w_i)$ along the trajectory are linear with forcing $O(D)$. Since $\sqrt{p_i}/B\to0$, the limiting matrix is lower triangular with diagonal $-c_*,-1,-\alpha_*<0$, where stars indicate limits. Hence these components are integrable. Indeed, use a bound $C\e^{-\omega s}$ on the limiting matrix exponential and integrate variation of constants on a late interval. A coefficient error below $\omega/(2C)$ permits absorption of its integral on the left.

For two survivors form the vector $V$ of their three differences. Then $V'=(N+o(1))V+O(D)$, with
\[
 N=\begin{pmatrix}-1&1&0\\ c_*/2&-c_*&c_*\\0&\alpha_*&-\alpha_*\end{pmatrix}.
\]
A positive diagonal similarity makes $N$ symmetric and $\det N=c_*\alpha_*/2\ne0$. In real eigen-coordinates $y$, the derivative of $\sum_l\operatorname{sgn}(\lambda_l)y_l^2$ is eventually at least $C_1|V|^2-C_2D$ for positive constants, since $V$ is bounded. Thus $V$ is square integrable. Expand the survivors' sum of $w_i\sqrt{p_i}$ about uniformity on their support. Each linear sum of deviations is minus the corresponding excluded mass. The quadratic remainder is controlled by squared pair differences and the excluded masses, proving the claim.
\end{proof}

\begin{proposition}\label{pr:crit}
The single-leader formula in Corollary~\ref{th:sel} remains valid for $d=1/2$ and $n>2$, giving $P_+=(n-1)/n$. For $n=2$ and $d=1/2$ the only limit is uniform.
\end{proposition}
\begin{proof}
It suffices to exclude convergence to equality for $n>2$. First, the $w_i$ eventually have a fixed weak order. Pair differences for any two countries satisfy \eqref{eq:gaps}. When an endpoint $P$ or $W$ vanishes in a nonzero difference vector and the remaining two coordinates have the same weak sign, all three subsequently have that strict sign. If the other two have opposite signs, the vanishing endpoint immediately takes the sign of $Y$, leaving opposite endpoint signs. At the next endpoint zero, a nonzero $Y$ must agree in sign with the other endpoint, or the incoming endpoint could not have approached zero from its previous side. Two simultaneous zeros also imply subsequent strict agreement. Thus a nonidentical pair has only finitely many endpoint zeros.

Suppose the limit is uniform. Write $a=p_1-1/n$ and $b=w_1-1/n$. Then $a=O(b)$. Indeed, all nonzero off-diagonal couplings in \eqref{eq:gaps} are eventually bounded below by a positive constant. Successive integrations over a unit interval using $\int D<\infty$ give $W(s)\ge C(P+Y+W)(s-1)$ for a fixed $C>0$ independent of $j,s$. The sum of gaps grows by at most a fixed factor over this interval. Sum over $j$ to obtain the estimate.

Fix an eventual runner-up $j$ in $w$. Expanding the coefficients of \eqref{eq:gaps} at equality gives
\[
 a_1+a_2=1+\frac n8(w_1+w_j-2/n)+O((a+b)^2),\qquad
 w_1+w_j-2/n\ge\frac{n-2}{n-1}b .
\]
Thus $a_1+a_2>1$ eventually and the minimum-gap estimate again gives a contradiction. Equation \eqref{eq:two} settles the remaining claims.
\end{proof}

\subsection{Stability of asymmetric coexistence}
\begin{proposition}\label{pr:stable}
Let $D=0$ and $0<d<1$. At a two-level equilibrium \eqref{eq:two} put $P=jx$. The normalized equilibrium is locally exponentially stable for $j=1$ and $P>1/2$. It is unstable if $j\ge2$ or $P<1/2$. If $P\ne1/2$, every trajectory converging to this equilibrium obeys \eqref{eq:strict} with $B_*=(1-d)(\sqrt x+\sqrt y)$.
\end{proposition}
\begin{proof}
Write $E=I-\pi\mathbf 1^T$ and restrict perturbations to the zero-sum space. At equilibrium the derivative of $f$ in $p$ is $I/2$ and that in $w$ is $E\operatorname{diag}(\sqrt{\pi_i})/(\sqrt x+\sqrt y)$. Zero-sum variations within either group and a mass transfer between groups give the latter derivative's eigenvalues
\[
 \frac12+h,\qquad \frac12-h,\qquad
 \frac12+h(1-2P),\qquad h=\frac{\sqrt x-\sqrt y}{2(\sqrt x+\sqrt y)},
\]
with multiplicities $j-1,n-j-1,1$. Each eigenvalue $\mu$ gives the matrix $N$ of Proposition~\ref{pr:subset} with entry $(2,3)$ replaced by $c_*\mu$. It is similar to a real symmetric matrix and its characteristic equation for $\xi\ge0$ reads
\[
 1=\frac{c_*}{\xi+c_*}\left(\frac{1}{2(\xi+1)}+
 \frac{\mu\alpha_*}{\xi+\alpha_*}\right).
\]
The right side decreases strictly from $1/2+\mu$. The variable $z$ contributes just one negative eigenvalue. This gives the stability assertions. For $P\ne1/2$ the equilibrium is hyperbolic. By the local stable manifold theorem any converging trajectory approaches it exponentially, so $B-B_*$ is integrable.
\end{proof}

\section{From coexistence to equal shares}\label{sec:sync}
Lemma~\ref{lem:bound} guarantees coexistence for every positive access fraction. How much common access makes all three share vectors converge to equality from every initial state? Throughout this section $D\ge0$ is constant. Synchronization means $p,q,w\to\unif$.

\begin{proposition}\label{pr:local}
Let $0=\lambda_1\le\lambda_2\le\cdots\le\lambda_n$ be the eigenvalues of $\mathcal L$. In the $(p,q,w,z)$ system the symmetric equilibrium $(\unif,\unif,\unif,\rho(1/\sqrt n)/k)$ is locally exponentially stable for $d>d_{\rm loc}$ and unstable for $d<d_{\rm loc}$, where
\[
 d_{\rm loc}=\frac{1}{2(1+D\lambda_2)}.
\]
At equality the linearization has a zero eigenvalue. All nonzero eigenvalues then have negative real part.
\end{proposition}
\begin{proof}
On the tangent space of the share simplices the first variation of $B$ vanishes at equality, and that of $f$ is $\Delta p/2+(1-d)\Delta w$. Write $z_*,c_*,\alpha_*$ for the equilibrium values. The scalar $z$ contributes the eigenvalue $-1/\tau-2kz_*$. For each graph mode orthogonal to the constants, put $a_j=1+D\lambda_j$, $j\ge2$. Its characteristic polynomial is
\[
 (\xi+a_j)(\xi+c_*)(\xi+\alpha_*)
 -c_*\left[\frac{\xi+\alpha_*}{2}+(1-d)\alpha_*(\xi+a_j)\right].
\]
Every root with nonnegative real part satisfies
\[
 1=\frac{c_*}{\xi+c_*}
 \left(\frac{1}{2(\xi+a_j)}+\frac{(1-d)\alpha_*}{\xi+\alpha_*}\right).
\]
In this half-plane the modulus of the right side is at most its value $1/(2a_j)+1-d$ at zero, with equality only there. On the positive real axis it decreases strictly to zero. Comparing the modes proves the claim.
\end{proof}

Now take uniform diffusion, $\mathcal L=I-\mathbf 1\mathbf 1^T/n$, and write $\theta=1/(1+D)$, so $d_{\rm loc}=\theta/2$. For $0\le\beta\le1$ and $R>1$ define
\begin{equation}\label{eq:phi}
\begin{aligned}
 \Psi_\beta(R)&=1+\frac{n\beta(R-1)}{n+(1-\beta)(R-1)},&
 U(R)&=\sqrt{\Psi_\theta(R)},\\
 \Phi(R)&=\frac{nR[U(R)-1]}{(R-1)[R+(n-1)U(R)]}.&&
\end{aligned}
\end{equation}

\begin{theorem}\label{th:sync}
Suppose $d>0$. Under uniform diffusion, all admissible initial states lead to synchronization if and only if
\begin{equation}\label{eq:sync}
 \boxed{\quad d>\Phi(R)\qquad \forall R>1.\quad}
\end{equation}
For $n=2$ this is equivalent to $d\ge\theta/2$. For $n>2$ it is equivalent to $d>\max_{R>1}\Phi(R)$, with the maximum strictly above $\theta/2$. If the condition fails, there is an asymmetric share equilibrium with one country ahead of all the others, which are tied.
\end{theorem}
\begin{proof}
Write $\mathcal R(v)=\max_i v_i/\min_i v_i$. For a positive share vector $v$ with $\mathcal R(v)\le R$,
\[
 \mathcal R\big(\beta v+(1-\beta)\unif\big)\le\Psi_\beta(R).
\]
Indeed, given the smallest component $y$, the largest is at most $\min\{Ry,1-(n-1)y\}$. Substitution into the ratio after mixing gives a bound maximized at the intersection of the two lines, attained by $v=(R,1,\ldots,1)/(R+n-1)$.

For $x'=a(s)(v-x)$ with $a$ and all shares bounded away from zero, $\limsup\mathcal R(x)\le\limsup\mathcal R(v)$. Indeed, for any $R$ larger than the right side, eventually $v_i-Rv_j\le0$, giving $\limsup(x_i-Rx_j)\le0$. Lemma~\ref{lem:bound} permits this argument in all three equations. Set $R=\limsup\mathcal R(q)$. Since $w$ tracks $q$ and $p$ tracks $\theta q+(1-\theta)\unif$, if $R>1$ then
\[
 R\le\limsup\mathcal R(f)
 \le U(R)\Psi_{1-d}(R).
\]
Since $R\le U(R)\Psi_{1-d}(R)$ is equivalent to $d\le\Phi(R)$, condition \eqref{eq:sync} forces $R=1$, giving synchronization.

Conversely, if \eqref{eq:sync} fails, continuity and $\Phi(\infty)=0$ give some $R>1$ with $d=\Phi(R)$. Take
\[
 q=w=\frac{(R,1,\ldots,1)}{R+n-1},\qquad
 p=\theta q+(1-\theta)\unif .
\]
Now $f_1/f_i=U(R)\Psi_{1-d}(R)=R$ for every $i>1$, so $f=q$. Set $z=\rho(B)/k$ and take $M(0)$ large enough for $A_i(0)\ge0$ to realize this equilibrium.

Finally, expansion of \eqref{eq:phi} gives
\[
 \Phi(1+)=\frac{\theta}{2},\qquad
 \Phi'(1+)=\frac{\theta(n-2)}{2n}\left(1-\frac{3\theta}{4}\right).
\]
This proves the assertion for $n>2$. For $n=2$, put $x=(R-1)/(R+1)$ and $\psi(x)=\operatorname{arctanh}(x)$. Then $\log\Psi_\beta(R)=2\psi(\beta x)$. Strict convexity of $\psi$ on $[0,1)$ gives, at $d=\theta/2$,
\[
 \log\!\big(U(R)\Psi_{1-d}(R)\big)
 =\psi(\theta x)+2\psi((1-d)x)
 <2\psi(x)=\log R .
\]
Hence $\Phi(R)<\theta/2$ for every $R>1$, with supremum $\theta/2$.
\end{proof}

For example, at $D=0$ we have $\Phi(R)=n\sqrt R/[(1+\sqrt R)(n-1+\sqrt R)]$. For $n>2$ its maximum at $R=n-1$ is $n/(n+2\sqrt{n-1})$. Between $1/2$ and this value, small perturbations of equality decay while some initial disparities persist indefinitely.

\section{Can compute shares persist under research exclusion?}\label{sec:const}
On any connected graph with constant $D>0$, for all $s$,
\[
 p(s+1)\ge\e^{-1}\exp(-D\mathcal L)p(s).
\]
Every matrix entry is positive, since in the shifted exponential series a path between any two vertices contributes a positive term. Thus all compute shares persist. The following result determines when the remaining shares can nevertheless vanish.

\begin{theorem}\label{th:uniform}
Take $d=0$ on the uniform network with country $1$ an initial common leader. Define
\[
 \Lambda(s)=s+\int_0^s D(v)\,\dd v,\qquad
 s_j=\Lambda^{-1}(j),\quad l_j=s_{j+1}-s_j\quad (j=0,1,\ldots).
\]
Then $q_1,w_1\to1$ if and only if $\sum_{j\ge0}l_j^2=\infty$. If the sum is finite, $q,w$ converge to a common strictly positive vector and $p\to\unif$.

In particular, every bounded $D$ yields exclusion in research shares. For constant $D$ put
\begin{equation}\label{eq:uniform}
 P_D=\frac{1+D/n}{1+D},\qquad P_L=\frac{D}{n(1+D)} .
\end{equation}
Then $p_1\to P_D$, $p_i\to P_L$ for $i>1$, and $B-\sqrt{P_D}$ decays exponentially. The test is \eqref{eq:strict} with $B_*=\sqrt{P_D}$. For $D>0$ every follower also satisfies
\begin{equation}\label{eq:positive}
 \lim_{s\to\infty}\frac{\log X_i(s)}s
 =\lim_{s\to\infty}\frac{\log F_i(s)}s
 =\rho(\sqrt{P_L})>0 .
\end{equation}
\end{theorem}
\begin{proof}
Fix $i>1$ and write $x=p_i/p_1$, $y=q_i/q_1$ and $v=w_i/w_1$. By \eqref{eq:gaps} each is strictly below one at positive times. Differentiation gives
\begin{equation}\label{eq:ratios}
\begin{aligned}
 x'&=a_0(y-x)+D b_0(1-x),& a_0&=q_1/p_1,\quad b_0=1/(np_1),\\
 y'&=a_1(\sqrt{x}v-y),&a_1&=cf_1/q_1,\\
 v'&=a_2(y-v),&a_2&=\alpha q_1/w_1 .
\end{aligned}
\end{equation}
All four coefficients are bounded above and away from zero. Since $\max(y,v)$ is nonincreasing, $1-y$ stays bounded away from zero after any positive time. Write $u=1-x$. Then $u'=a_0(1-y)-(a_0+Db_0)u$. The decay kernel in variation of constants lies between $\exp[-C(\Lambda(s)-\Lambda(t))]$ and $\exp[-c_0(\Lambda(s)-\Lambda(t))]$, with $C\ge c_0>0$. Consequently
\begin{equation}\label{eq:blocks}
 \int_0^\infty u(s)\,\dd s<\infty\quad\Longleftrightarrow\quad
 \sum_j l_j^2<\infty .
\end{equation}
Indeed, the triangle $t\le s$ inside any sufficiently late interval $[s_j,s_{j+1}]$ contributes at least a fixed positive multiple of $l_j^2$. Intervals $i,j$ with $i\le j$ contribute at most $C\e^{-c_0(j-i)}l_i l_j$. Sum using $2l_i l_j\le l_i^2+l_j^2$. The initial term is integrable.

Put $H_x=1-\sqrt{x}$, so $u/2\le H_x\le u$. The difference $\Delta=y-v$ obeys
\[
 \Delta'=-(a_1+a_2)\Delta-a_1 H_xv .
\]
Thus $\Delta$ changes sign at most once, $v$ is eventually monotone and $\int|\Delta|<\infty$. Since $\Delta'$ is bounded, $\Delta\to0$ and $y,v$ have a common limit. If it is positive, integration gives integrability of $H_x$. Conversely, if $H_x$ is integrable then $\min(y,v)'\ge-CH_x\min(y,v)$ keeps the common limit positive. In that case $u$ is integrable and $u'\le C$, so $u\to0$. Apply \eqref{eq:blocks} to every follower and normalize.

For bounded $D$, the $l_j$ are bounded away from zero and the equation for $u$ gives $\liminf u>0$. Choose $\theta<1$ with $\sqrt x\le\theta$ eventually. For $\theta<\theta_1<1$, the derivative of $\max(y/\theta_1,v)$ is bounded above by a fixed negative multiple of that maximum in either active case. Thus $y,v$ decay exponentially. For constant $D$, the equation $p_i'+(1+D)p_i=q_i+D/n$ yields the stated limits with exponential convergence, hence exponential convergence of $B$. Finally, for $r_i=kF_i/X_i$,
\[
 \tau r_i'=k\sqrt{p_i}-r_i-\tau r_i^2,\qquad (\log X_i)'=r_i .
\]
For $D>0$ scalar comparison gives $r_i\to\rho(\sqrt{P_L})>0$, proving \eqref{eq:positive}.
\end{proof}

For example, if $D(s)=(1+s)^\beta$ with $\beta\ge0$, the ratio of the largest to the smallest value of $1+D$ on any block is uniformly bounded since $l_j\le1$. Hence $\sum l_j^2$ and $\int_0^\infty(1+D)^{-1}\dd s$ converge or diverge together. Research exclusion occurs precisely for $\beta\le1$.

\subsection{A four-country example}
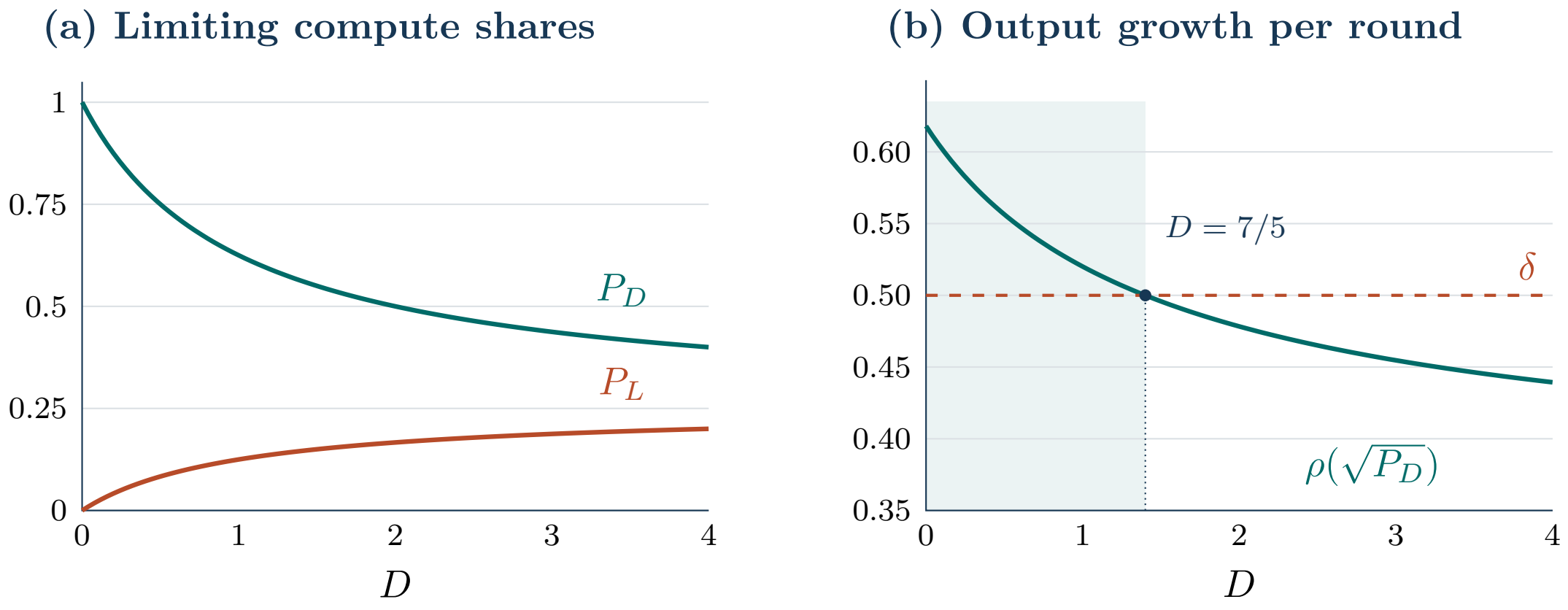
\begin{figure}[!htbp]
\centering
\begin{tikzpicture}[font=\small]
\begin{scope}[x=1.42cm,y=3.7cm]
\node[anchor=west,font=\small\bfseries,text=ink] at (-.35,1.18) {(a) Limiting compute shares};
\foreach \y in {0,0.25,0.5,0.75,1}{
 \draw[ink!15] (0,\y)--(4,\y);
 \node[left,font=\scriptsize] at (0,\y){$\y$};}
\draw[ink] (0,1.05)--(0,0)--(4,0);
\foreach \x in {0,1,2,3,4}{\node[below,font=\scriptsize] at (\x,0){$\x$};}
\draw[sea,very thick,domain=0:4,samples=101] plot (\x,{(1+\x/4)/(1+\x)});
\draw[rust,very thick,domain=0:4,samples=101] plot (\x,{\x/(4*(1+\x))});
\node[sea] at (3.45,.54){$P_D$};
\node[rust] at (3.45,.31){$P_L$};
\node at (2,-.18){$D$};
\end{scope}
\begin{scope}[xshift=7.65cm,x=1.42cm,y=13cm]
\node[anchor=west,font=\small\bfseries,text=ink] at (-.35,.336) {(b) Output growth per round};
\fill[sea!8] (0,0) rectangle (1.4,.285);
\foreach \y/\val in {0/0.35,.05/0.40,.1/0.45,.15/0.50,.2/0.55,.25/0.60}{
 \draw[ink!15] (0,\y)--(4,\y);
 \node[left,font=\scriptsize] at (0,\y){$\val$};}
\draw[ink] (0,.30)--(0,0)--(4,0);
\foreach \x in {0,1,2,3,4}{\node[below,font=\scriptsize] at (\x,0){$\x$};}
\draw[sea,very thick,domain=0:4,samples=101] plot (\x,{(sqrt(1+4*sqrt((1+\x/4)/(1+\x)))-1)/2-.35});
\draw[rust,dashed,thick] (0,.15)--(4,.15) node[above left] {$\delta$};
\draw[ink,densely dotted] (1.4,0)--(1.4,.15);
\fill[ink] (1.4,.15) circle (1.55pt);
\node[ink,anchor=west,font=\scriptsize] at (1.43,.196){$D=7/5$};
\node[sea] at (2.85,.032){$\rho(\sqrt{P_D})$};
\node at (2,-.051){$D$};
\end{scope}
\end{tikzpicture}
\caption{Constant uniform diffusion. The left panel gives the shares of the leader and of each follower. Shading on the right marks the blow-up region, excluding its endpoint.}\label{fig:compare}
\end{figure}

Take $n=4$, $d=0$, $k=\tau=1$, $K=0.8$, $\delta=0.5$, $\ell=0$ and an initial common leader. By Theorem~\ref{th:uniform}, blow-up is equivalent to $\sqrt{P_D}>\delta(1+\tau\delta)=3/4$, or $D<7/5$. Both $D=1$ and $D=2$ give compute coexistence and research exclusion, but only the former gives finite-time blow-up. Figure~\ref{fig:compare} plots the exact formulas.

\subsection{Follower shares, computing capacity and AI stocks}

Exclusion has different implications for computing capacity and AI stocks. A follower's AI stock can have a finite limit even when its computing capacity grows without bound.

\begin{theorem}\label{th:rates}
Suppose $D=d=0$, $H>0$ and $p_1,q_1,w_1\to1$. Set $B_*=1$, $\rho=\rho(1)$, $z_*=\rho/k$, $\gamma=1/\tau+\rho$ and $b=\min\{1,\gamma,2\rho\}$. Then $M\sim M_*\mathrm e^{\rho s}$ and $F\sim z_*M_*\mathrm e^{\rho s}$ for some $M_*>0$. For each $i>1$, $F_i$ decays exponentially, $A_i$ has a finite limit and there exists $C_i>0$ such that
\[
 p_i(s)\sim C_i s^m \mathrm e^{-bs},\qquad
 m=\begin{cases}
 \mathbf 1_{\{\gamma=1\}}, & b<2\rho,\\
 2\bigl(\mathbf 1_{\{b=1\}}+\mathbf 1_{\{b=\gamma\}}\bigr), & b=2\rho .
 \end{cases}
\]
If $T<\infty$, then $u_i(t(s))\sim S_0\mathrm e^{aT}C_i s^m\mathrm e^{(K-b)s}$. Hence $u_i\to0$ if and only if $K<b$. When $K=b$ and $m=0$, $u_i$ has a finite positive limit. In every other case $u_i\to\infty$.
\end{theorem}

\begin{proof}
By hypothesis $B\to B_*$. Since $\tau(z-z_*)'=B-B_*-[1+\tau k(z+z_*)](z-z_*)$, we have $z\to z_*$ and hence $c\to\gamma>\rho$. Fix any $i>1$ and write $p=p_i,q=q_i,w=w_i$. Then
\[
 p'+p=q,\qquad q'+cq=G=\frac{\sqrt p\,w}{\tau z},\qquad w'=kz(q-w).
\]
Given $0<\xi<\rho$, take $\epsilon>0$ small. Since $p\to0$, eventually $c-\epsilon kz>\xi$ and $\sqrt p/(\tau z)<\epsilon(kz-\xi)$. Thus $(q+\epsilon w)'\le-\xi(q+\epsilon w)$, yielding $q+w=O(\mathrm e^{-\xi s})$ and $p=O(\mathrm e^{-\zeta s})$ for every $0<\zeta<\min\{1,\rho\}$. These estimates hold for all followers, so $B-1$ decays exponentially. The equation for $z-z_*$ gives exponential decay of $z-z_*$ and $c-\gamma$. Integrating $M'/M=kz$ and using $F=zM$ proves the aggregate asymptotics.

Choose $\xi+\zeta/2>\rho$. Then $G=O(\mathrm e^{-(\xi+\zeta/2)s})$. Since $\gamma>\rho$, integration gives $q=O(\mathrm e^{-(\rho+\delta_0)s})$ for some $\delta_0>0$. Thus $F_i=Fq$ decays exponentially and
\[
 Mw=H/n+A_i\longrightarrow X_{i,\infty}=H/n+A_i(0)+k\int_0^\infty F_i(s)\,\mathrm ds\in(0,\infty),
 \qquad w\sim\frac{X_{i,\infty}}{M_*}\mathrm e^{-\rho s}.
\]

Now take any $0<\xi<b$. Choose $N>0$ so that $N(c-\xi)>1$ eventually, then take $0<\epsilon<(1-\xi)/N$. The bound $G\le\epsilon p+C_\epsilon w^2$ gives
\[
 (p+Nq)'+\xi(p+Nq)\le NC_\epsilon w^2=O(\mathrm e^{-2\rho s}).
\]
Since $\xi<2\rho$, we obtain $p+q=O(\mathrm e^{-\xi s})$. Set $h(s)=\exp(-\int_s^\infty(c(v)-\gamma)\,\mathrm dv)$. Then $h\to1$ and $(hq)'+\gamma hq=hG$.

If $b<2\rho$, take $\xi$ close enough to $b$ that $\rho+\xi/2>b$. Then $G=O(\mathrm e^{-(b+\delta_0)s})$ for some $\delta_0>0$. If $\gamma=b$, integration gives a finite positive limit for $\mathrm e^{bs}hq$. Integrating $p'+p=q$ yields the extra factor $s$ precisely when $b=1$. If $\gamma>b=1$, then $\mathrm e^s q$ is integrable, so $\mathrm e^s p$ has a finite positive limit.

Now suppose $b=2\rho$. Put $x=\mathrm e^{bs}p$, $y=h\mathrm e^{bs}q$, $\alpha_0=1-b$ and $\beta_0=\gamma-b$. The asymptotics of $w$ give
\[
 x'+\alpha_0 x=h^{-1}y,\qquad y'+\beta_0 y=W(s)\sqrt{x},\qquad
 W(s)=\frac{h\mathrm e^{\rho s}w}{\tau z}
 \longrightarrow W_*=\frac{X_{i,\infty}}{\tau z_*M_*}>0.
\]
Replace $\sqrt x$ by an input $\phi$ and let $\mathcal V\phi$ be the resulting $x$ with zero initial data. This linear operator preserves order and $x=R+\mathcal V\sqrt{x}$, where $R$ is the first component for zero input and the original initial data. Put $P=(1+s)^m$. If $v'+\theta v\sim C(1+s)^\nu$ with $C>0$ and $\nu,\theta\ge0$, integration gives leading term $(C/\theta)(1+s)^\nu$ for $\theta>0$ and $C(1+s)^{\nu+1}/(\nu+1)$ for $\theta=0$. Apply this rule first to $y$ and then to $x$. Since $m/2+\mathbf 1_{\{\beta_0=0\}}+\mathbf 1_{\{\alpha_0=0\}}=m$, we obtain
\[
 \frac{\mathcal V\sqrt P}{P}\longrightarrow J>0,\qquad
 \frac{R}{P}\longrightarrow0 .
\]
The second limit follows from the homogeneous equations. Both damping coefficients are positive if $m=0$, while $R=O(1+s)$ if $m\ge2$.

Let $l_L,U_L$ be the minimum and maximum of $x/P$ on $[0,L]$. Order preservation gives, throughout this interval,
\[
 \frac RP+\sqrt{l_L}\,\frac{\mathcal V\sqrt P}{P}
 \le \frac xP \le
 \frac RP+\sqrt{U_L}\,\frac{\mathcal V\sqrt P}{P}.
\]
Thus $U_L\le C(1+\sqrt{U_L})$ is uniformly bounded. A sufficiently late minimum gives $l_L\ge(J/2)\sqrt{l_L}$. Earlier minima have a uniform positive lower bound by positivity on a fixed compact interval. Let $l,U$ denote the lower and upper limits of $x/P$. Restarting the integrations at any fixed time leaves $J$ unchanged and the initial term negligible. Use the infimum and supremum over this tail in place of $l_L,U_L$. Letting first $s$ and then the starting time tend to infinity gives $l\ge J\sqrt l$ and $U\le J\sqrt U$. Hence $l=U=J^2$. Substitution into $u_i=S_0\mathrm e^{at+Ks}p_i$ proves the assertion about absolute computing capacity.
\end{proof}

\section{A direct comparison of the two models}\label{sec:compare}
The aggregate accounting identities agree. With $\mathcal A=\sum_i A_i$ we have $\mathcal A'=kF$, just as $A'=kF$ in Section~\ref{sec:agg}. The models differ in how this total becomes available to individual countries. For $d=1$, matched initial totals, compute shares and outputs imply identical $p,F_i$ and clocks. For $d<1$, even if we start with $A_i(0)=p_i(0)A(0)$, the national model gives
\begin{equation}\label{eq:deviation}
 \frac{\dd}{\dd s}(A_i-p_i\mathcal A)
 =(kF-\mathcal A)(q_i-p_i)+D\mathcal A(\mathcal Lp)_i .
\end{equation}
The right side generally differs from zero. Accumulated capacity can remain under domestic control after compute is reallocated. This changes both stability at equality and aggregate growth.

A nonconstant graph mode of eigenvalue $\lambda$ decays exponentially in the linearization precisely for $d>1/2-D\lambda$ in the aggregate model and $d>1/[2(1+D\lambda)]$ in the national model. For $\lambda>0$ sufficient diffusion offsets the lack of sharing in the aggregate model. In the national model no finite constant diffusion stabilizes that mode at $d=0$.

\begin{theorem}\label{th:contrast}
Take $n=4,d=0,k=\tau=1,K=0.8,\delta=0.5,\ell=0$ as in Figure~\ref{fig:compare}, with uniform diffusion $D=1$. Match $p(0)$, $F_i(0)$ and total $A(0)>0$ and set $A_i(0)=p_i(0)A(0)$. If $p_1(0)>p_i(0)$ and $F_1(0)\ge F_i(0)$ for all $i>1$, then the two models start with identical available labor but have the different limits in Table~\ref{tab:diff}.
\end{theorem}
\begin{table}[htbp]\centering
\caption{Matched initial conditions and parameters. A follower is any $i>1$.}\label{tab:diff}
\vspace{4pt}\small\renewcommand{\arraystretch}{1.15}
\begin{tabular}{@{}lcc@{}}\toprule
Quantity & Aggregate $A$ & National $A_i$ \\
\midrule
Leader's compute share & $1/4$ & $5/8$\\
Individual follower's compute share & $1/4$ & $1/8$\\
Leader's output share & $1/4$ & $1$\\
Individual follower's output share & $1/4$ & $0$\\
$B_*$ & $1/2$ & $\sqrt{5/8}$\\
$\lim s^{-1}\log F(s)$ & $\rho(1/2)<1/2$ & $\rho(\sqrt{5/8})>1/2$\\
Calendar lifetime & $T=\infty$ & $T<\infty$\\
\bottomrule\end{tabular}
\end{table}
\begin{proof}
The national result follows from Theorem~\ref{th:uniform}. In the aggregate model diffusion keeps each $p_i$ bounded away from zero and hence each $q_i$ as well. Write $R=\limsup\mathcal R(q)$ using the ratio notation of Theorem~\ref{th:sync}. Since $p'=2((q+\unif)/2-p)$ and $\mathcal R(f)\le\mathcal R(p)^{3/2}$,
\[
 R\le\Psi_{1/2}(R)^{3/2}
 =\left(\frac{5R+3}{R+7}\right)^{3/2}.
\]
If $R>1$, set $x=R^{1/3}-1>0$. Then
\[
 R^{2/3}(R+7)-(5R+3)=4x+2x^2+5x^3+5x^4+x^5>0 ,
\]
a contradiction. Thus $p,q\to\unif$ and $B\to1/2$. Since $\rho(1/2)<\delta$, equation \eqref{eq:test} rules out blow-up.
\end{proof}

\paragraph{Numerical check.} Take $H=A(0)=F(0)=1$ and $p(0)=q(0)=(0.4,0.2,0.2,0.2)$. We integrated the normalized equations to $s=300$ by classical fourth-order Runge--Kutta with steps $0.02$ and $0.01$. Both runs gave $(p_1,q_1,z)$ equal to $(0.250000,0.250000,0.366025)$ for aggregate accumulation and $(0.625000,1.000000,0.520083)$ for national accumulation to six decimal places. The share displayed as one remains strictly below one at every finite round.

Only the rule governing unshared capacity has changed. An empirical distinction is whether independently deployable research tools move in proportion to compute when it is reallocated. The next two sections return to the national model.

\section{Absorption delays and absolute exclusion}\label{sec:delay}
Let \(G\) be the distribution of calendar time from disclosure to independent replication. Domestic validation has its own time scale \(\tau\), measured in rounds. Set \(J_{ij}=1/n\), write \(\widehat S(t(s))=S(s)\), and extend it by \(S_0\) for \(t<0\). Suppose replication reallocates computing capacity in proportion to its global level at disclosure. Countries receive equal inflows and contribute in proportion to current shares. Thus
\begin{equation}\label{eq:pool}
\begin{aligned}
 P_G(t)&=\int_{[0,\infty)}\widehat S(t-y)\,\dd G(y),&
 D(s)&=D_{\rm tr}\,t'(s)\frac{P_G(t(s))}{S(s)},\\
 p'&=q-p+D(s)(\unif-p),& D_{\rm tr}&>0 .
\end{aligned}
\end{equation}
Since \(Jp=\unif\) for every past allocation, the delay affects only the volume of redistribution. If older methods scale fully to current capacity, replacing \(P_G\) by \(\widehat S\) removes this effect. In calendar time the history integral is Lipschitz in the supremum norm, giving local uniqueness and existence in the interior. The bound \(D\le D_{\rm tr}t'\) preserves continuation over finite round intervals.

\begin{theorem}[A criterion for loss of absolute computing capacity]\label{th:tail}
Suppose \(d=0,\ H>0,\ T<\infty\), and initially \(p_1>p_i,\ q_1\ge q_i,\ w_1\ge w_i\) for each \(i>1\). Set
\[
 \rho=\rho(1),\quad \gamma=\rho+1/\tau,\quad b=\min\{1,\gamma,2\rho\},
 \quad \nu=\min\{K,\rho\}-\delta,\quad m=K/\nu .
\]
Then \(p_1,q_1,w_1\to1\), \(\nu>0\), and \(m\ge1\). For each \(i>1\), \(A_i\) has a finite limit and
\begin{equation}\label{eq:zerocrit}
 \boxed{\quad u_i\to0\quad\Longleftrightarrow\quad
 K<b\quad\text{and}\quad G([0,h])=o(h^{m-1})\quad(h\downarrow0).\quad}
\end{equation}
Moreover, if \(K<b\) and \(G([0,h])/h^{m-1}\to L_G\in[0,\infty]\), then
\begin{equation}\label{eq:tailvalue}
 \lim_{s\to\infty}S(s)p_i(s)=\frac{D_{\rm tr}\nu C_*}{n(1-K)}L_G,\qquad
 C_*=\lim_{h\downarrow0} h^m\widehat S(T-h)\in(0,\infty).
\end{equation}
\end{theorem}
\begin{proof}
\emph{Research by followers.} Since \(\int_0^\infty D\le D_{\rm tr}T\), Theorem~\ref{th:van} gives \(p_1,q_1,w_1\to1\), \(B\to1\), and \(z\to z_*=\rho/k\). By Theorem~\ref{th:time}, \(\nu>0\) and \(\log F/s\to\rho\), so \(t'\) and \(D\) decay exponentially. Fix \(i>1\). With \(\sqrt{p_i}/B\) treated as a coefficient along the solution, the vector \((q_i,p_i,w_i)\) solves a linear system with forcing \((0,D/n,0)\) and limiting matrix
\[
 \begin{pmatrix}-\gamma&0&0\\1&-1&0\\\rho&0&-\rho\end{pmatrix}.
\]
All eigenvalues are negative, so the three components decay exponentially. The same holds for \(B-1\) and, by the scalar equation, \(z-z_*\). Hence \(c-\gamma\in L^1\), \(M\sim M_*\e^{\rho s}\), and \(F\sim z_*M\). For \(Y_i=X_i+k\tau F_i\), the bound \(Y_i'=kX_i\sqrt{p_i}\le kY_i\sqrt{p_i}\) keeps \(Y_i\) bounded. Thus monotone \(A_i\) has a finite limit and \(w_i\sim \omega_i \e^{-\rho s}\) for some \(\omega_i>0\). Substitution into the clock equation gives, for some \(C_t>0\),
\[
 h=T-t(s)\sim(C_t/\nu)\e^{-\nu s},\qquad t'\sim\nu h,\qquad
 S\sim S_0 \e^{aT} \e^{Ks}.
\]
Thus \(C_*=S_0\e^{aT}(C_t/\nu)^m\) and \(D\to0\).

\emph{Domestic lower bounds.} Integrating \(p_i'\ge q_i-(1+D)p_i\) and \(q_i'\ge-cq_i\) gives \(p_i\ge C \e^{-s}\), \(q_i\ge C \e^{-\gamma s}\). Integrating the first inequality over the last round also gives \(p_i\ge C \e^{-\gamma s}\). Eventually \(f_i\ge C \e^{-\rho s}\sqrt{p_i}\). Substitution into the equation for \(q_i\) gives a cooperative lower system with subsolution
\[
 (\underline p,\underline q)=\xi \e^{-2\rho s}(1,2).
\]
Start late enough that \(D<1\), then take \(\xi>0\) small enough for initial ordering and \(C\sqrt{\xi}\ge2\xi\). Both right sides are then nonnegative at the subsolution. Hence \(p_i\ge C \e^{-bs}\), excluding loss when \(K\ge b\). Here and below \(C\) denotes a varying positive constant.

\emph{Inflow from replication.} Let \(K<b\) and set \(u=S p_i,\ v=S q_i,\ R=D_{\rm tr}t'P_G(t(s))/n\). Then
\begin{equation}\label{eq:uw}
\begin{aligned}
 u'&=(K+at'-1-D)u+v+R,\\
 v'&=(K+at'-c)v+\frac{c w_i\sqrt S}B\sqrt u .
\end{aligned}
\end{equation}
If \(R\to R_0<\infty\), both \(u,v\) stay bounded. Indeed \(w_i\sqrt S\to0\). Using \(\sqrt u\le1+u\), choose a fixed large \(N\) to get \((u+Nv)'\le-\epsilon(u+Nv)+C\) eventually for some \(\epsilon>0\), since \(K<\min(1,\gamma)\). The second equation gives \(v\to0\), then the first gives \(u\to R_0/(1-K)\). Conversely, monotonicity of \(P_G\) and \(t'\sim C_t \e^{-\nu s}\) give \(R(\sigma)\ge C R(s)\) on \([s,s+1]\). Integration yields \(u(s+1)\ge C R(s)\). This covers \(R\to\infty\) and shows that \(u\to0\) forces \(R\to0\) even without assuming convergence of \(R\).

\emph{Probability of rapid replication.} Restricting to \(y\le h\) gives \(hP_G(T-h)\ge C G([0,h])/h^{m-1}\), proving necessity and the case \(L_G=\infty\). For finite \(L_G\), interchanging nonnegative integrals gives
\[
 h\int_{[0,\infty)}\frac{\dd G(y)}{(h+y)^m}
 =\int_0^\infty\frac{G([0,hx])}{(hx)^{m-1}}
 \frac{m x^{m-1}}{(1+x)^{m+1}}\,\dd x\ \longrightarrow\ L_G .
\]
The first factor is bounded and the weight integrates to one, so dominated convergence applies. For fixed \(\epsilon>0\), delays \(y\ge\epsilon\) contribute \(O_\epsilon(h)\) both on the left and to \(hP_G(T-h)\). On the remaining interval use the relative error in \(\widehat S(T-h-y)\sim C_*(h+y)^{-m}\) as \(h+y\downarrow0\). Sending \(h\downarrow0\) and then \(\epsilon\downarrow0\) gives \(hP_G(T-h)\to C_*L_G\). Now use \(t'\sim\nu h\).
\end{proof}

\paragraph{Equal means, different outcomes.} Keep the initial ordering and take \(\ell=0\), \(K<\min\{b,\rho(n^{-3/2})\}\), and \(\delta=K/2\). The lead persists, so \(B\ge w_1\sqrt{p_1}\ge n^{-3/2}\). Theorem~\ref{th:time} ensures finite-time blow-up for both laws, with \(m=2\). If replication always takes \(\theta>0\) days, a follower has \(u_i\to0\). For an exponential delay of the same mean, \(G([0,h])\sim h/\theta\), hence \(u_i\to D_{\rm tr}\nu C_*/[n\theta(1-K)]>0\). The follower's share tends to zero in both cases.

\section{Why invest when exclusion is foreseeable?}\label{sec:game}
Let $n\ge 2$, $D=d=0$ and $H>0$. For each $i>1$, assume initially $p_1\ge p_i$, $q_1\ge q_i$ and $w_1\ge w_i$, with at least one strict inequality. Countries choose measurable open-loop efforts $e_i(s)\in[0,U]$. Effort improves shared research methods. Each country builds its own AI stock from domestic validated output. Thus
\[
 Q=\sum_i e_i,\qquad E(s)=\int_0^s Q(v)\,dv,\qquad k(s)=\eta Q(s),\qquad A_i'=k(s)F_i.
\]
For $U>\xi>0$ and $\chi,\sigma,V>0$, country $i$ maximizes
\[
 J_i=\int_0^\infty \mathrm e^{-\sigma s}
 \left[\xi(e_i-Q/n)-\tfrac12e_i^2-\chi Q\right]ds+V p_i(\infty).
\]
Current payoffs include relative credit, effort costs and a common cost. Long-run control has a separate, undiscounted value. Benefits from absolute output and losses from blow-up are omitted.

\begin{proposition}\label{pr:game}
Set $e_* = \xi(1-1/n)-\chi$. If $e_*>0$, the unique pure open-loop Nash equilibrium is $e_i=e_*$ for all $i$ almost everywhere, and $p_1\to1$. If $e_*\le0$, no such equilibrium exists. Joint zero effort uniquely maximizes total payoff up to null sets in both cases.
\end{proposition}
\begin{proof}
Write $X_i=H/n+A_i$. Fix $i>1$ and set $P=p_i/p_1$, $Y=F_i/F_1$, $R=X_i/X_1$. Then
\[
 P'=\frac{q_1}{p_1}(Y-P),\qquad
 Y'=\frac{X_1\sqrt{p_1}}{\tau F_1}(\sqrt P R-Y),\qquad
 R'=k\frac{F_1}{X_1}(Y-R).
\]
The unit cube is invariant, so $p_1,q_1,w_1\ge1/n$ and $n^{-3/2}\le B\le1$. The $z$ equation and bounded $k$ give positive lower and upper bounds for $z$, hence for the first two coefficients and $F_1/X_1$. For $x'=a(y-x)$ with $a\ge0$ and $\int_0^\infty a=\infty$, integration yields $\bar x\le\bar y$ and $\underline x\ge\underline y$, using bars for upper and lower limits.

If $E(\infty)=\infty$, the initial strict inequality propagates to $P,Y$ through the first two equations and then to $R$ since $\int_0^\infty k=\infty$. Thus the ratios enter an invariant cube $[0,m]^3$ with $m<1$. Hence $\bar P\le\bar Y\le\sqrt m\,\bar R\le\sqrt m\,\bar Y$, giving $p_1\to1$.

If $E(\infty)<\infty$, then $M'/M=kz$ keeps $M$ bounded. Each $X_i$ converges monotonically to a finite positive limit, so $R\to R_*>0$. For sufficiently small $0<\epsilon\le(\inf R)^2$, the region $P,Y\ge\epsilon$ is invariant. Thus
\[
 \bar P\le R_*\sqrt{\bar P},\qquad
 \underline P\ge R_*\sqrt{\underline P}>0,\qquad
 p_i(\infty)=\frac{w_i(\infty)^2}{\sum_j w_j(\infty)^2}>0 .
\]

With finite cumulative effort, country 1 could switch to constant positive effort after round $N$, raising its terminal share strictly to one at a discounted flow cost of order $O(\mathrm e^{-\sigma N})$. Thus cumulative equilibrium effort must diverge. Bounded-interval deviations then preserve terminal shares. Maximizing $e_*e_i-e_i^2/2$ pointwise forces $e_i=\max\{e_*,0\}$, ruling out $e_*\le0$. For $e_*>0$, the others alone ensure infinite cumulative effort, so no unilateral deviation can improve terminal shares. This proves sufficiency. Finally, relative rewards cancel and terminal values sum to $V$, leaving zero effort as the unique aggregate optimum.
\end{proof}

\section{Conclusions and scope}
The allocation of AI capacity affects selection and calendar lifetime. In Table~\ref{tab:diff} two identical aggregate accumulation laws give opposite conclusions about blow-up. Consider national accumulation. Without common access, validated output can concentrate in one country even when diffusion protects the compute share of every country. Equal access to a positive fraction of AI labor preserves all three shares. Convergence to equality requires more, depending on network structure and initial disparities. Theorem~\ref{th:sync} gives the global test for the uniform network.

Feedback governs the gain in research capacity per round. The duration of rounds determines finite calendar lifetime. For a given limiting allocation, $\tau\rho^2+\rho=kB_*$ relates validation time, conversion efficiency and the competitive outcome. Any fixed positive waiting time per round removes the singularity. Experimental, energy or equipment constraints may require a different duration law.

A test could follow a fixed suite of repeatable research tasks and record independently deployable tools, actual access, compute and accepted results separately. One could test proportionality of $A_i'$ to $F_i$ and the dependence of $F_i+\tau F_i'$ on $\sqrt{p_i}L_i$, then estimate round duration independently. No national data have been fitted here. Heterogeneous conversion efficiencies, depreciation or permanent additions to other countries' own stocks after disclosure would require revisiting symmetry and the thresholds. Local eigenvalues alone do not settle global convergence on an arbitrary network.

\clearpage
\section*{Author contributions and declaration of AI use}
\noindent\textbf{Research questions and model design.} Xing Liang formulated the research questions, proposed the initial two-country system of differential equations and called for an extension to multiple countries to study finite-time blow-up, coexistence and competitive defeat. He asked which mechanism distinguishes AI research from earlier technological change, proposed graph diffusion in place of directed migration and introduced the issue of delays in absorbing knowledge. He identified the limitation of prescribing AI research capacity in advance and proposed treating both capacity and validated output as dynamic variables with mutual positive feedback. He subsequently proposed independent national variables $A_i$ and requested that both the aggregate $A$ model and the national $A_i$ model be retained in separate sections for comparison. These modeling decisions were developed through successive discussions with ChatGPT.

\medskip\noindent\textbf{AI assistance.} ChatGPT (OpenAI, GPT-6) proposed specific functional forms and formulated the equations within this framework, carried out the mathematical analysis, supplied the theorem statements, proofs and conclusions, prepared the example and figure, drafted both language versions and typeset the manuscripts in \LaTeX.

\begingroup
\linespread{1.02}\selectfont

\endgroup
\end{document}